\documentclass[10pt,conference]{IEEEtran}
\usepackage[T1]{fontenc}
\usepackage{amsmath,amssymb,booktabs,array,graphicx,xcolor,placeins}
\usepackage{microtype}

\newcolumntype{L}[1]{>{\raggedright\arraybackslash}p{#1}}
\usepackage{tikz}
\usetikzlibrary{arrows.meta,positioning}
\usepackage[hidelinks]{hyperref}
\hypersetup{pdftitle={Efficient Assertion Judgment Needs More than a Good Detector: A Measurement Audit of Budget-Constrained Agentic Verification},pdfauthor={Mujing Li}}
\newcommand{\tableStyle}{\footnotesize\renewcommand{\arraystretch}{1.12}}
\newcommand{\tableNote}[1]{\par\smallskip\begin{minipage}{\linewidth}\footnotesize\raggedright #1\end{minipage}}

\title{Efficient Assertion Judgment\\
Needs More than a Good Detector:\\[0pt]
{\Large A Measurement Audit of Budget-Constrained Agentic Verification}}
\author{
  \IEEEauthorblockN{Mujing Li}
  \IEEEauthorblockA{
    \textit{Dept. of Electrical and Systems Engineering} \\
    \textit{University of Pennsylvania}, Philadelphia, PA, USA \\
    mujingli@engineering.upenn.edu
  }}
\date{December 2026}

\begin{document}
\maketitle
\lefthyphenmin=2
\righthyphenmin=3

\begin{abstract}
Verifying LLM-agent claims against fixed evidence typically pairs a sentence selector with a stronger verifier. We ask when a higher selection score actually lowers total verification loss. Across four complementary audits, we show that the answer depends on target labels, selection budgets, execution interface, and prefix caching. Switching the target label reverses selector rankings on identical scores. On the 4,745-sentence prose subset of 426 coding-agent reports, global selection favors mmBERT by 16 known errors; our allocation, ranking, and coverage (ARC) decomposition attributes 32.72 true positives to annotation coverage, offset by 16.72 from lower conditional precision. Under per-report budgets ($k=3$), none of 15 evidence-free selectors beats a length baseline, while only evidence-aware MiniCheck consistently does so on 343 fully annotated sources. On 343 sources, MiniCheck selected 19 more errors than length under the same top-three budget, but the verifier detected only eight more; at the default penalties, verifying all sentences in a batch yielded lower loss than either shortlist. Uncached single-sentence verification catches more errors than batching at 5.2 times the compute, while cached routing depends on realized prefix reuse. Local probes show strong reuse for pure-attention models, but hybrid Qwen3.5-4B recomputes 516--517 tokens on 71/72 follow-up calls on llama.cpp. We provide a cache-aware cost model and a five-item audit checklist.
\end{abstract}


\section{Introduction}
\label{sec:intro}

Agentic workflows let LLMs make assertions that guide later actions: a test passed, a number came from a log, or a regression test will be added. Recent audits document discrepancies between agent reports and observable progress, leakage into completion judgments, and promises that agents cannot fulfill~\cite{zhang2026progress,zhu2026selfreport,smyth2026overclaim,tang2026empty}. Verifying claims in parallel can catch such errors before they compound.

\begin{figure*}[!t]\centering
\includegraphics[width=0.81\textwidth]{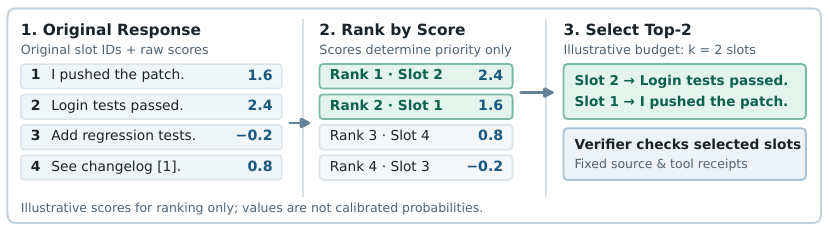}
\caption{Conceptual overview of the two-stage verification pipeline. An upstream selector retains the original sentence positions and scores each sentence, but these scores only determine review priority. Their actual impact on total verification loss depends on target label definition, per-report quotas, batch versus single-sentence execution, and engine-level prefix caching.}
\label{fig:sentrank}
\end{figure*}

Running an LLM-as-a-judge on every sentence is expensive. A two-stage pipeline therefore uses a cheaper sentence selector to rank candidates and sends only the top sentences, together with fixed reference evidence, to a verifier (Fig.~\ref{fig:sentrank}). The economic outcome depends on whether the selector's score translates into lower total verification loss after four downstream stages: target label definition, budget allocation across reports, batch versus single-sentence execution, and prefix caching in the serving engine.

\begin{table*}[!t]\centering\small
\caption{Comparison with closely related work by research direction, controlled variables, and audit contribution.}
\label{tab:related}
\footnotesize\setlength{\tabcolsep}{4pt}\renewcommand{\arraystretch}{1.08}
\begin{tabular*}{\linewidth}{@{\extracolsep{\fill}}L{0.16\textwidth}L{0.25\textwidth}L{0.25\textwidth}L{0.27\textwidth}@{}}
\toprule
Direction & Representative Work & Primary Focus & Our Audit Contribution \\
\midrule
Budgeted verification & Tang \& Zhan 2026; Park et~al.\ 2026; BudgetVerify 2026; CEDAR 2025 & Optimize allocation given fixed $p, q, c$ or candidate scores & Hold text and scores fixed; test stability across labels, quotas, and interfaces \\
\addlinespace[2.5pt]
Batching \& caching & Xie \& Alanwar 2026; Lumer et~al.\ 2026; Song 2026; Marconi 2025; Jev 2026 & Batch interference, cache cost models, hybrid SSM checkpoints & Couple real BF16 batch/single verdicts, hybrid SSM reuse, and $(H, C_g, \gamma)$ trade-offs \\
\addlinespace[2.5pt]
Labels \& construct validity & Cronbach \& Meehl 1955; Jacobs \& Wallach 2021; AFaCTA 2024; FaithDetector 2026 & Construct validity, guideline drift, agent report faithfulness & Same-score label-swap reversals; Exact ARC coverage split on 426 sparse reports \\
\addlinespace[2.5pt]
Grounded verification & MiniCheck 2024; SWE-Verifier 2026 & Joint evidence encoding, selective test-time checking & Show evidence-free zero-shot selectors lose to length; compare Top-$k$, cascade, and 3-way routing \\
\bottomrule
\end{tabular*}
\end{table*}

Prior work on budgeted verification and routing optimizes decision rules \emph{given fixed upstream inputs}~\cite{tang2026,park2026,jenq2026,cedar2025}. We instead audit how selection decisions propagate into end-to-end verification loss when candidate text, model weights, and reference evidence are held fixed. Across four complementary audits, this paper makes four contributions:
\begin{enumerate}\setlength{\itemsep}{5pt}
\item \textbf{Construct-mismatch audit.} Holding sentences, weights, and predicted scores identical, we show that switching only the target label definition reverses or sharply shifts selector rankings across ANAH, Knesset, and ExpertQA\allowbreak---an upstream score cannot be evaluated apart from the downstream verification target.
\item \textbf{Exact ARC Decomposition and sparse-coverage audit.} Combining Shapley attribution and the Kitagawa identity, we split global top-$K$ true-positive gains into cross-report allocation, within-report ranking, annotation-coverage capture, and conditional precision. On sparse coding-agent reports, this reveals that an apparent offline gain is driven by annotation coverage while at $k=3$ on FaithDetector all 15 zero-shot evidence-free selectors fail to beat character length; on fully annotated sources, only evidence-aware MiniCheck consistently does so.
\item \textbf{End-to-end execution and routing study.} Coupling a cache-aware cost equation with real BF16 and FP8 verifier verdicts across 343 primary and 80 holdout sources (three verifier families), we show that MiniCheck Top-3 selected 19 more errors than length on 343 sources at the same top-three budget, while the verifier detected eight more; at the default penalties, Full Batch had lower loss than either shortlist. Uncached single-sentence verification catches more errors than batching at several times the compute, while the winning routed policy shifts across false-alarm penalties, gate costs, and cache discounts.
\item \textbf{Empirical prefix-caching audit and checklist.} Direct local measurements show that realized prefix reuse follows model state architecture rather than pricing tables: pure-attention models achieve strong reuse across engines, whereas hybrid attention--SSM \texttt{Qwen3.5-4B} remains blocked at a checkpoint-sized recomputation floor on \texttt{llama.cpp}. We synthesize these findings into a cache-aware plug-in cost model (Eq.~\eqref{eq:plugin}) and a five-item deployment checklist.
\end{enumerate}

\section{Related Work}
\label{sec:related}

Table~\ref{tab:related} positions this paper. Work on budgeted verification and routing optimizes a decision given upstream scores, risk estimates, or serving costs~\cite{tang2026,park2026,jenq2026,cedar2025,chen2024frugalgpt}. Batching and caching studies analyze interference, cache pricing, and checkpoint reuse~\cite{xie2026,lumer2026,song2026,jev2026,marconi2025}. We examine how target labels and per-report quotas change the apparent value of selection, then compare verification policies under explicit cost assumptions.

Grounded verification spans claim detection~\cite{hassan2017claimbuster,li2026contextclaim,bell2025less,wright2020pu,guo2022}, construct validity and guideline effects~\cite{cronbach1955,jacobs2021,afacta2024,majer2024}, and fixed-evidence benchmarks~\cite{faithdetector2026,ragtruth2024,tofueval2024}. Atomic claim evaluation includes FActScore, VeriScore, FaStFact, and ALCE~\cite{min2023factscore,song2024veriscore,wan2025fastfact,gao2023alce}; selective test-time checking and cost-sensitive rules~\cite{swe2026,think2026,elkan2001cost} motivate the decision comparison. Evidence-aware MiniCheck~\cite{minicheck2024} contrasts with evidence-free encoders such as mmBERT~\cite{mmbert2026} and Harrier~\cite{harrier2026}. Shapley attribution and the Kitagawa decomposition provide established tools for separating interacting contributions; we combine them in a controlled selection grid to distinguish cross-report allocation, within-report ranking, and annotation-coverage effects in budgeted claim verification. We hold candidate text, model weights, and reference evidence fixed and vary only target, budget, interface, and cache.

\section{Methodology: Unified Audit Framework}
\label{sec:method}

Evaluating an upstream sentence selector requires a common yardstick for downstream verification cost. We express token charges, cache discounts, false alarms, and missed errors in one loss, then separate global-selection gains into allocation, ranking, and annotation-coverage effects.

\subsection{Two-Stage Pipeline and Cache-Aware Cost Model}
\label{sec:cost-model}

Consider an agent report containing $m$ candidate sentences accompanied by fixed reference evidence. A verification policy selects a subset of sentences $A$ and sends them to a verifier (either batched together or one sentence at a time). On the evaluated pool, let $\mathrm{TP}$, $\mathrm{FP}$, and $\mathrm{FN}$ denote the counts of correctly flagged errors, false alarms, and missed errors, respectively, and let $C$ be the total compute cost of running the selector and verifier. We measure end-to-end performance by the total verification loss:
\begin{equation}
L = C + H \cdot \mathrm{FP} + B \cdot \mathrm{FN},
\label{eq:loss}
\end{equation}
where $H$ and $B$ are the false-alarm and missed-error penalty weights. All terms in $L$ and its policy-difference form are expressed in uncached input-token equivalents. The default penalties are $H=3{,}000$ and $B=100{,}000$, with output-to-input price ratio $\rho=8$; we also sweep $H$ and the gate cost $C_g$. We define $C_g=g\times N_{\mathrm{MC}}$, where $N_{\mathrm{MC}}$ is the number of MiniCheck input tokens and $g\in\{0,0.25\}$ is the gate multiplier. MiniCheck's error score is $1-p_{\mathrm{support}}$.

Comparing a new policy against a baseline on the same ground-truth pool requires tracking how compute shifts across uncached input tokens ($I_{\mathrm{unc}}$), cache-write tokens ($I_{\mathrm{write}}$), cache-read tokens ($I_{\mathrm{read}}$), output tokens ($O$), and request overhead ($R$). Defining $\Delta X \equiv X_{\mathrm{new}} - X_{\mathrm{base}}$ and noting that $\Delta \mathrm{FN} = -\Delta \mathrm{TP}$ on a fixed pool, the normalized loss difference is
\begin{equation}
\begin{split}
\Delta\widetilde{L} ={}& \Delta I_{\mathrm{unc}} + \alpha\,\Delta I_{\mathrm{write}} + \gamma\,\Delta I_{\mathrm{read}} \\
&+ \rho\,\Delta O + \kappa\,\Delta R + \widetilde{C}_g + h\,\Delta\mathrm{FP} - b\,\Delta\mathrm{TP},
\end{split}
\label{eq:plugin}
\end{equation}
where $\alpha=c_{\mathrm{write}}/c_I$, $\gamma=c_{\mathrm{read}}/c_I$, $\rho=c_O/c_I$, $\kappa=c_R/c_I$, $\widetilde{C}_g=\Delta C_g$, $h=H$, and $b=B$. Lower loss is better; the new policy improves iff $\Delta\widetilde L<0$. We set request overhead to zero and reprice recorded token counts under hypothetical Gemini-, Anthropic-, and OpenAI-style tariffs. For each source, we estimate the reusable prefix as the shortest single-call input minus five tokens.

The four audits vary distinct inputs to this decision rule. Construct mismatch holds sentences and scores fixed while changing the target label. Quota and coverage separate allocation and ranking gains from sparse annotation. Execution and routing measure token cost, $\Delta\mathrm{FP}$, and $\Delta\mathrm{TP}$ across interfaces. Prefix caching tests whether engine reuse realizes the discount $\gamma$; tokens that cannot be reused instead contribute to $\Delta I_{\mathrm{unc}}$.

\subsection{Per-Report Budgets and Exact ARC Decomposition}
\label{sec:arc}

In live deployment, agent reports arrive one at a time. A system cannot wait to collect hundreds of reports and pool sentences globally; instead, it operates under a \emph{per-report budget} $k$, selecting at most $\min(k, m_r)$ sentences from a report of length $m_r$ (with analytic tie expectations at cutoff ties). Offline benchmarks, by contrast, often rank all sentences across all reports together and evaluate a \emph{global top-$K$} slice.

When a model outperforms a simple baseline (such as selecting the longest sentences) under global top-$K$ selection but loses under per-report $k$, two distinct effects are mixed together: how many slots each report receives (\emph{cross-report allocation}), and which sentences are chosen within each report (\emph{within-report ranking}). To separate them cleanly, we form a $2 \times 2$ grid of true-positive counts $\mathrm{TP}(A, R)$, where $A \in \{M, L\}$ sets the per-report slot counts using either the model ($M$) or character length ($L$), and $R \in \{M, L\}$ orders sentences within each report. Using Shapley symmetric attribution~\cite{shapley1953}, the total gap $\Delta\mathrm{Total} = \mathrm{TP}(M,M) - \mathrm{TP}(L,L)$ decomposes exactly into
\begin{align}
\Delta\mathrm{Alloc} &= \tfrac{1}{2}\big[\mathrm{TP}(M,L) - \mathrm{TP}(L,L)\big] \nonumber\\
&\quad + \tfrac{1}{2}\big[\mathrm{TP}(M,M) - \mathrm{TP}(L,M)\big], \nonumber\\
\Delta\mathrm{Rank}  &= \tfrac{1}{2}\big[\mathrm{TP}(M,M) - \mathrm{TP}(M,L)\big] \nonumber\\
&\quad + \tfrac{1}{2}\big[\mathrm{TP}(L,M) - \mathrm{TP}(L,L)\big], \nonumber\\
I &= \mathrm{TP}(M,M) - \mathrm{TP}(M,L) \nonumber\\
&\quad - \mathrm{TP}(L,M) + \mathrm{TP}(L,L),
\label{eq:arc}
\end{align}
where $\Delta\mathrm{Total} = \Delta\mathrm{Alloc} + \Delta\mathrm{Rank}$, and $I$ measures the interaction when allocation and ranking change together.

A second confound arises when a benchmark only annotates a fraction of candidate sentences. A selector can appear to find more errors simply by picking more \emph{annotated} sentences rather than achieving higher precision. For any two cells $(J_1, \pi_1)$ and $(J_0, \pi_0)$ with positive annotated counts $J_1,J_0>0$---where $J$ is the number of selected sentences that have ground-truth labels and $\pi = \mathrm{TP}/J$ is the conditional precision on those annotated sentences---the Kitagawa identity~\cite{kitagawa1955} splits the difference exactly into
\begin{equation}
\begin{split}
\mathrm{TP}_1 - \mathrm{TP}_0 ={}& \underbrace{(J_1 - J_0)\frac{\pi_1 + \pi_0}{2}}_{\Delta\mathrm{Cov}\text{ (coverage capture)}} \\
&+ \underbrace{(\pi_1 - \pi_0)\frac{J_1 + J_0}{2}}_{\Delta\mathrm{Prec}\text{ (conditional precision)}}.
\end{split}
\label{eq:kitagawa}
\end{equation}
We apply this identity to each of the four marginal comparisons in Eq.~\eqref{eq:arc} before averaging over the two orders. When every candidate sentence is annotated (100\% coverage), $J_1 = J_0 = K$, so $\Delta\mathrm{Cov} \equiv 0$ by construction. Together, the two decompositions constitute \emph{Exact ARC Decomposition}.

\subsection{Controlled Isolation Design and Benchmarks}
\label{sec:materials}

\begin{figure*}[!t]
\centering
\resizebox{0.97\textwidth}{!}{%
\begin{tikzpicture}[node distance=10pt,every node/.style={font=\footnotesize}]
\node[draw=blue!50!black,rounded corners,fill=blue!4,inner sep=5pt,text width=.28\textwidth,minimum height=46pt,align=center] (a) {\textbf{Construct Mismatch}\\ANAH, ExpertQA, Knesset\\Same scores $\times$ switched targets};
\node[draw=orange!70!black,rounded corners,fill=orange!6,inner sep=5pt,text width=.28\textwidth,minimum height=46pt,align=center,right=of a] (b) {\textbf{Quota \& Coverage}\\426 FaithDetector; 343 RAGTruth/TofuEval\\Global top-$K$ vs.\ per-report $k$};
\node[draw=red!70!black,rounded corners,fill=red!5,inner sep=5pt,text width=.28\textwidth,minimum height=46pt,align=center,right=of b] (c) {\textbf{Execution \& Caching}\\35B BF16: 343 + 80 holdout\\Batch vs.\ Single; 16-source KV probe\\Prefix reuse across architectures};
\draw[-{Latex[length=2mm]},thick] (a)--(b);
\draw[-{Latex[length=2mm]},thick] (b)--(c);
\node[below=4pt of a,text width=.28\textwidth,align=center,font=\scriptsize] (la) {Isolates target definition};
\node[below=4pt of b,text width=.28\textwidth,align=center,font=\scriptsize] (lb) {Isolates budget \& coverage};
\node[below=4pt of c,text width=.28\textwidth,align=center,font=\scriptsize] (lc) {Isolates interface \& engine};
\node[draw=black!40,rounded corners,fill=black!2,inner sep=5pt,text width=.88\textwidth,align=center,below=12pt of lb] (d) {Unified plug-in cost model: $\Delta\widetilde{L}=\Delta I_{\mathrm{unc}}+\alpha\Delta I_{\mathrm{write}}+\gamma\Delta I_{\mathrm{read}}+\rho\Delta O+\kappa\Delta R+\widetilde{C}_g+h\Delta\mathrm{FP}-b\Delta\mathrm{TP}$};
\draw[-{Latex[length=2mm]},thick,black!55] (la.south) -- (la.south |- d.north);
\draw[-{Latex[length=2mm]},thick,black!55] (lb.south) -- (lb.south |- d.north);
\draw[-{Latex[length=2mm]},thick,black!55] (lc.south) -- (lc.south |- d.north);
\end{tikzpicture}}
\caption{Controlled isolation across the four audit layers. Independent benchmarks isolate each variable; the four audits test distinct assumptions.}
\label{fig:mapping}
\end{figure*}
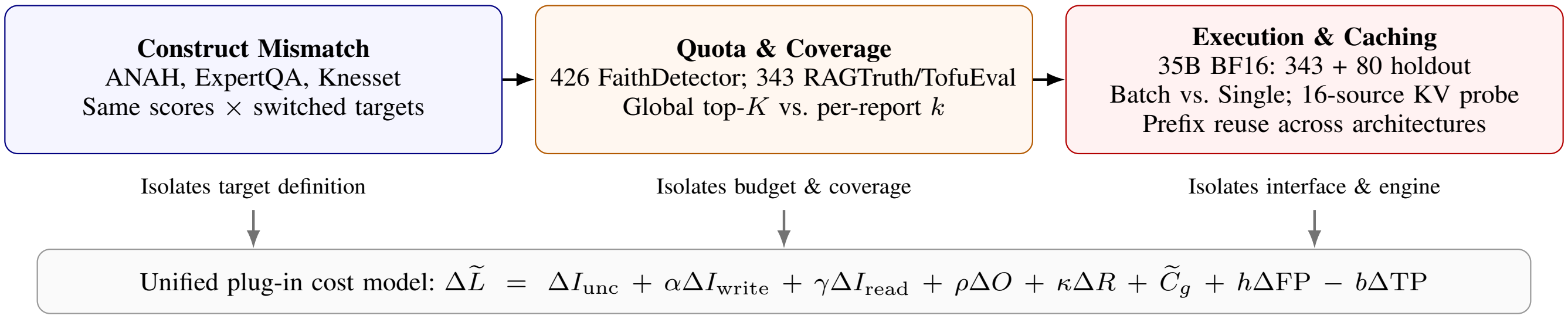

Table~\ref{tab:materials} and Fig.~\ref{fig:mapping} summarize the four controlled audits and the assumption isolated by each.

\begin{table*}[!t]\centering\small
\caption{Overview of the four controlled benchmark layers. Each layer isolates one propagation gap; the four audits test distinct assumptions. Full filtering counts and model training provenance appear in the appendices.}
\label{tab:materials}
\footnotesize\setlength{\tabcolsep}{4pt}\renewcommand{\arraystretch}{1.08}
\begin{tabular*}{\linewidth}{@{\extracolsep{\fill}}L{0.18\textwidth}L{0.25\textwidth}L{0.22\textwidth}L{0.29\textwidth}@{}}
\toprule
Audit Layer & Benchmark Material & Scale \& Coverage & Isolated Variable \\
\midrule
1. Construct mismatch & ANAH (zh/en), ExpertQA, \mbox{Knesset}~\cite{anah2024,expertqa2024,knesset2025} & 5,221 zh / 6,598 en / 9,546 dual-label / 4,283 labeled & Identical sentences and scores; vary only the target label \\
\addlinespace[2.5pt]
2. Quota \& coverage & FaithDetector coding-agent \mbox{reports}~\cite{faithdetector2026} & 426 reports, 8,092 sentences, 1,229 annotated (15.2\%), 293 errors & Global top-$K$ vs.\ per-report $k$; 15 evidence-free selectors vs.\ length \\
\addlinespace[2.5pt]
3. Full coverage \& 35B execution & RAGTruth (news) + TofuEval (meetings)~\cite{ragtruth2024,tofueval2024} & 343 primary sources (1,704 sentences, 132 errors) + 80-source holdout; 100\% annotated & Eliminates coverage bias ($\Delta\mathrm{Cov}\equiv 0$); evidence-aware vs.\ evidence-free; end-to-end 35B policies \\
\addlinespace[2.5pt]
4. Prefix caching & 16-source local serving probe & 16 sources, 88 single-sentence calls & Pure-attention vs.\ hybrid attention--SSM prefix reuse across engines \\
\bottomrule
\end{tabular*}
\end{table*}

\textbf{Models and evaluation scope.} To test whether upstream selectors can beat a simple character-length baseline without seeing external evidence, we evaluate 15 learned sentence selectors spanning four model families: fine-tuned multilingual encoders (\texttt{mmBERT}~\cite{mmbert2026} with full-report or sentence-only context), frozen \texttt{mmBERT} sequence readouts (BiLSTM and BiSSM), frozen \texttt{Harrier-0.6B}~\cite{harrier2026} sentence embeddings with linear, RBF, and sentence-level Transformer heads, and surface $n$-gram classifiers (Naive Bayes and TF-IDF logistic regression). All 15 models are trained on Claimify~\cite{metropolitansky2025} and CACDD~\cite{cacdd} factual-claim annotations; their evaluation on FaithDetector tests \emph{zero-shot cross-task transfer without reference evidence}. A three-selector full-coverage control (mmBERT, lexical novelty, MiniCheck) is evaluated on RAGTruth/TofuEval. As an evidence-aware counterpart, we evaluate \texttt{MiniCheck-FT5}~\cite{minicheck2024} (770M nominal / 783M loaded parameters), which jointly encodes the reference evidence and candidate sentence.

For end-to-end LLM verification, we evaluate official \texttt{Qwen4-35B-A3B} in native BF16 precision via OpenRouter. All 343 primary sources and 80 holdout sources follow one frozen protocol; Appendix~\ref{app:v9details} reports endpoint pinning, decoding, parsing, retries, and caching-probe settings. Dataset filtering, selector provenance, and positive-control details appear in Appendices~\ref{app:data}, \ref{app:provenance}, and \ref{app:positive}. For prefix caching, we compare pure-attention \texttt{Gemma-3-4B}~\cite{gemma3report} against hybrid Gated DeltaNet \texttt{Qwen3.5-4B}~\cite{qwen35,yang2025gateddeltanet} on local \texttt{llama-server}, supplemented by cross-engine vLLM checks. 

Unless noted otherwise, confidence intervals use 2,000 source-clustered bootstrap resamples (seed 20261219); simultaneous intervals for label-swap comparisons use 4,000 paired bootstrap resamples with Bonferroni correction.

\begin{figure}[!t]\centering
\includegraphics[width=0.95\columnwidth]{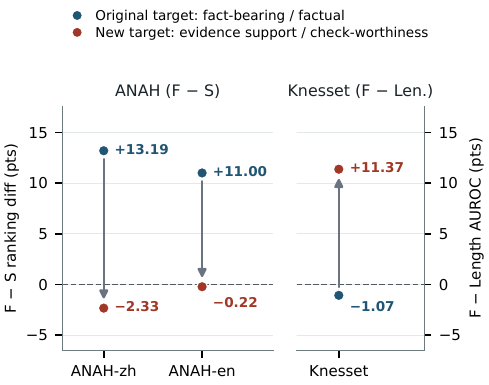}
\caption{Construct mismatch reverses or shifts model rankings on identical scores. Left: full-report minus sentence-only within-response ranking accuracy (percentage points) on Chinese and English ANAH across two targets. Right: full-report minus character-length corpus AUROC (percentage points) on Knesset across factuality vs.\ check-worthiness. The two panels use distinct y-axis definitions and are not pooled.}
\label{fig:label}
\end{figure}

\section{Results}
\label{sec:results}

\subsection{Construct Mismatch: Switching Target Labels Reverses Rankings}
\label{sec:results-label}

We keep the sentences, model weights, and predicted scores identical and change only what counts as a positive target. This isolates target definition from ranking quality.

\begin{figure*}[!t]\centering
\includegraphics[width=0.81\textwidth]{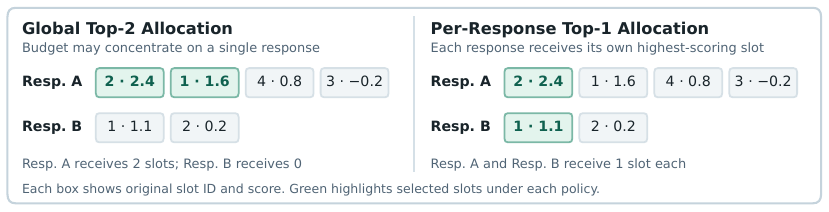}
\caption{Global top-$K$ selection versus per-report top-$k$ selection. Global pooling allows one report to absorb many review slots, whereas online deployment enforces a fixed cap per arriving report. Exact ARC Decomposition separates these cross-report allocation shifts from within-report ranking quality.}
\label{fig:slot}
\end{figure*}

Table~\ref{tab:labels} and Fig.~\ref{fig:label} show that rankings need not survive this change. On Chinese ANAH (5,221 sentences), supplying the full report to \texttt{mmBERT} beats scoring each sentence in isolation by $+13.19$ percentage points in within-response ranking accuracy when the target is ``contains factual content.'' Keeping the exact same scores and switching the target to ``evidence-supported'' reverses that advantage to $-2.33$ points---a drop of $-15.52$ points (simultaneous 95\% CI $[-24.52, -7.59]$). English ANAH (6,598 sentences) shows the same collapse, falling from $+11.00$ to $-0.22$ points (simultaneous 95\% CI $[-23.45, -2.00]$).

\begin{table}[!t]\centering\small
\caption{Ranking shifts when switching target definitions on identical frozen scores. Simultaneous 95\% CIs refer to changes in the reported margins.}
\label{tab:labels}
\tableStyle\setlength{\tabcolsep}{1.2pt}
\begin{tabular*}{\linewidth}{@{\extracolsep{\fill}}llrr@{}}
\toprule
Dataset & Metric & Target Switch & 95\% CI \\
\midrule
ANAH-zh & Full $-$ Sent.\ ranking & $+13.19 \to -2.33$ & $[-24.52, -7.59]$ \\
ANAH-en & Full $-$ Sent.\ ranking & $+11.00 \to -0.22$ & $[-23.45, -2.00]$ \\
Knesset & Full $-$ Length AUROC & $-1.07 \to +11.37$ & $[+9.02, +15.76]$ \\
ExpertQA & Corpus AUROC & $0.616 \to 0.453$ & -- \\
\bottomrule
\end{tabular*}
\end{table}

\begin{figure*}[!t]\centering
\includegraphics[width=0.82\textwidth]{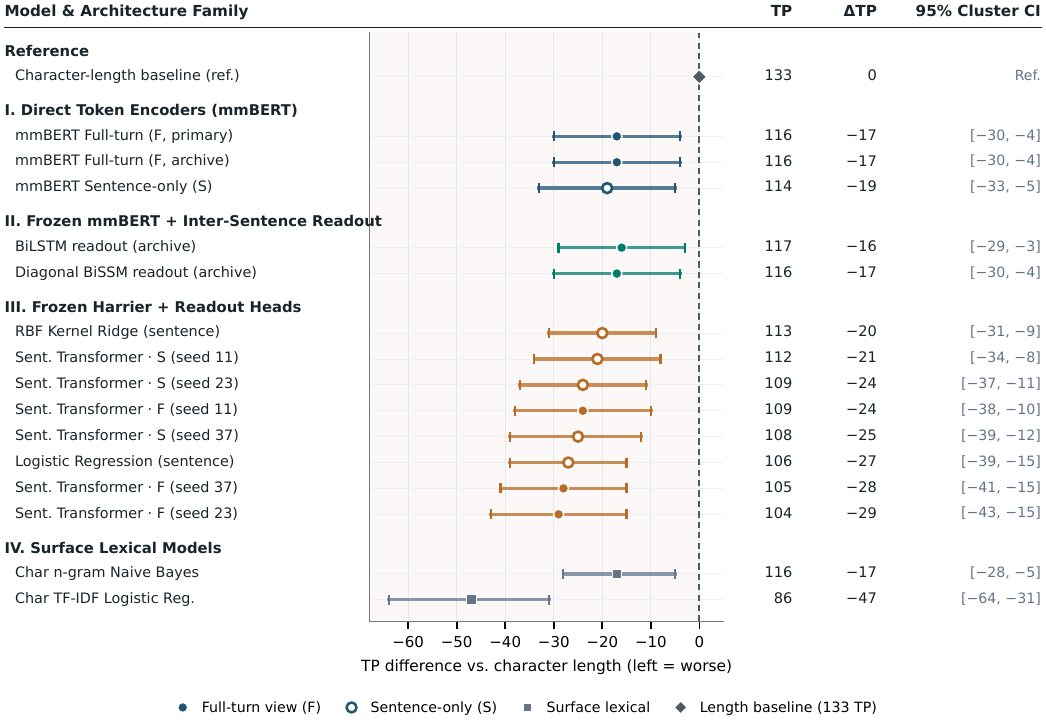}
\caption{Per-report $k=3$ performance of 15 zero-shot evidence-free selectors relative to the character-length baseline (133 TP) on 426 FaithDetector reports, with 95\% source-clustered bootstrap CIs. Every learned selector falls below character length.}
\label{fig:forest}
\end{figure*}

Knesset shows a further ranking reversal, while ExpertQA shows a change in discrimination for one fixed score. On Knesset parliamentary speeches (4,283 annotated sentences), full-report \texttt{mmBERT} trails character length by $-1.07$ AUROC points on ``factuality,'' yet beats length by $+11.37$ points on ``check-worthiness''---a $+12.44$-point jump (simultaneous 95\% CI $[+9.02, +15.76]$). On ExpertQA's 9,546 dual-labeled sentences, the same full-report \texttt{mmBERT} scores achieve $0.616$ AUROC for ``needs citation'' but drop below random ($0.453$) for ``expert-marked error.'' Even character length itself flips direction across tasks (favoring longer sentences on Chinese ANAH and ExpertQA, but shorter sentences on English ANAH; detailed length bounds appear in Appendix~\ref{app:bounds}). In short, upstream selector scores cannot be interpreted in isolation from the downstream verification construct they are meant to serve.

\subsection{Quota and Coverage Bias: Offline Gains vs.\ Per-Report Reality}
\label{sec:results-quota}

On real coding-agent reports, we compare learned evidence-free selectors with character length under per-report budgets and examine why global offline rankings can differ (Fig.~\ref{fig:slot}).

\textbf{Sparse-coverage coding reports (FaithDetector, 426 reports).} On 426 FaithDetector reports (8,092 candidate sentences, 1,229 author-annotated, 293 known errors), per-report selection favors character length. At $k=3$ sentences per report (1,029 selected sentences total), simply picking the longest sentences catches $133.0$ known errors. Full-report \texttt{mmBERT} catches only $116.0$ (a gap of $-17$, 95\% CI $[-30, -4]$). \emph{None of the 15 zero-shot evidence-free selectors across all four model families outperforms character length} at $k=3$ (Fig.~\ref{fig:forest}, Table~\ref{tab:perreport}). Restricting the pool to prose narrowed the $k=3$ gap to $-13$ TP for \texttt{mmBERT} (95\% CI $[-26.0, 0.0]$); the direction was unchanged.

\begin{table}[!t]\centering\small
\caption{FaithDetector (426 reports): per-report $k$ known errors caught (analytic tie expectation).}
\label{tab:perreport}
\tableStyle\setlength{\tabcolsep}{3pt}
\begin{tabular*}{\linewidth}{@{\extracolsep{\fill}}lrrrrr@{}}
\toprule
$k$ & Length & mmBERT-F & mmBERT-Arch & Char.\ NB & Selected \\
\midrule
1 & 63.0 & 53.0 & 54.0 & 63.0 & 426 \\
2 & 104.5 & 96.0 & 95.0 & 98.0 & 798 \\
3 & 133.0 & 116.0 & 116.0 & 116.0 & 1,029 \\
\bottomrule
\end{tabular*}
\end{table}

\begin{figure}[!t]\centering
\includegraphics[width=0.95\columnwidth]{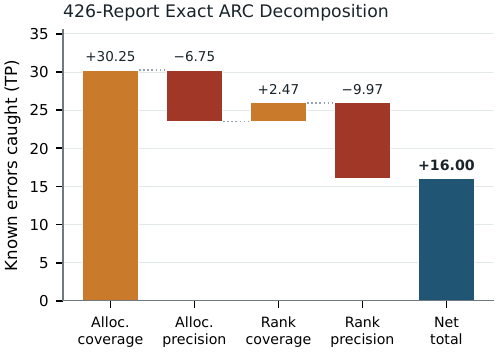}
\caption{Exact ARC Decomposition of global $K=426$ prose selection on FaithDetector. The apparent $+16.00$ TP gain comprises a coverage contribution of $+32.72$ TP and a conditional-precision contribution of $-16.72$ TP.}
\label{fig:arc}
\end{figure}

\textbf{Why does the same selector look better offline?} Under an offline global top-$K$ budget ($K=426$ on the prose pool), the same \texttt{mmBERT} scores appear to beat character length by $+16.00$ TP ($69$ vs.\ $53$). Exact ARC Decomposition (Fig.~\ref{fig:arc}) splits this headline gain into $+23.50$ from cross-report allocation and $-7.50$ from within-report ranking (interaction $I=-3.00$). Splitting further by annotation coverage shows that \texttt{mmBERT} selects more \emph{annotated} sentences ($J=256$ vs.\ $150$), creating $+32.72$ total coverage capture (allocation $+30.25$, ranking $+2.47$), while the conditional-precision terms contribute $-6.75$ and $-9.97$ TP. Here 84.8\% of all 8,092 candidate sentences are unannotated, compared with 74.1\% in the prose-only $K=426$ pool. The unannotated selections comprise 170 sentences for \texttt{mmBERT} and 276 for character length. The recorded worst-case bounds are $[-209,+135]$ TP, consistent with an implied overlap of 51 unannotated selections (Appendix~\ref{app:faith}). Restricting both methods to the common 1,229 annotated pool flips global $K=426$ back in favor of character length ($130$ vs.\ $107$).

\begin{figure*}[!t]\centering
\includegraphics[width=0.94\textwidth]{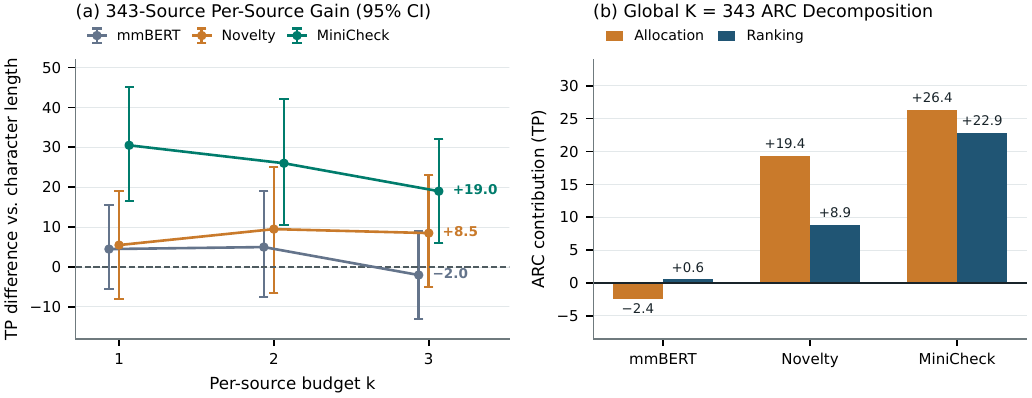}
\caption{Full-coverage positive control on 343 sources (100\% annotated, $\Delta\mathrm{Cov}\equiv 0$). (a) Total $\Delta$TP under per-source quotas ($k=1/2/3$) over character length with 95\% clustered CIs; only MiniCheck has a positive lower bound at all three budgets. (b) Global $K=343$ Exact ARC allocation and ranking components.}
\label{fig:positive}
\end{figure*}

\textbf{Full-coverage positive control (343 RAGTruth/TofuEval sources).} To remove sparse-coverage confounds altogether ($\Delta\mathrm{Cov} \equiv 0$), we test mmBERT, a lexical novelty heuristic, and MiniCheck on 343 fully annotated sources (1,704 sentences, 132 errors; Fig.~\ref{fig:positive}, Table~\ref{tab:positive}); the 15 learned selectors were evaluated on FaithDetector. Without reference evidence, zero-shot \texttt{mmBERT} fails to beat character length at $k=1/2/3$: all three 95\% CIs cross zero (global ARC $-1.78$). A lexical novelty heuristic gains globally ($+28.22$, mostly via cross-report allocation $+19.36$) yet still fails to beat length reliably per source (all $k=1/2/3$ CIs cross zero). Only \texttt{MiniCheck}, which jointly encodes the fixed reference evidence alongside each candidate sentence, beats character length consistently at every per-report budget ($+30.5/+26.0/+19.0$ TP, all 95\% CIs strictly positive) and achieves both strong allocation ($+26.36$) and ranking ($+22.86$) gains in global ARC.

\begin{table}[!t]\centering\small
\caption{343-source full-coverage control: per-source $\Delta$TP over character length and global $K=343$ Exact ARC.}
\label{tab:positive}
\tableStyle\setlength{\tabcolsep}{1.5pt}
\begin{tabular*}{\linewidth}{@{\extracolsep{\fill}}lrrrr@{}}
\toprule
Selector & $k=1$ & $k=2$ & $k=3$ & ARC T / A / R \\
\midrule
mmBERT (no ev.) & $+4.5$ & $+5.0$ & $-2.0$ & $-1.78/-2.39/+0.61$ \\
Novelty (lexical) & $+5.5$ & $+9.5$ & $+8.5$ & $+28.22/+19.36/+8.86$ \\
MiniCheck (ev.) & $\mathbf{+30.5}$ & $\mathbf{+26.0}$ & $\mathbf{+19.0}$ & $\mathbf{+49.22}/+26.36/+22.86$ \\
\bottomrule
\end{tabular*}
\end{table}

\subsection{Execution Interfaces, Routing, and Cost Regimes}
\label{sec:results-exec}

We connect the evidence-aware \texttt{MiniCheck} selector to a 35B LLM verifier (\texttt{Qwen4-35B-A3B}, official BF16) and compare batch, single-sentence, mini-batch, and routed execution using Eq.~\eqref{eq:plugin}. The same comparison tests whether the rankings hold on unseen data.

We evaluate all policies across all 343 primary sources (1,704 sentences, 132 errors) and then apply the frozen thresholds once to an independent 80-source RAGTruth holdout set (474 sentences, 34 errors; zero article overlap). Tables~\ref{tab:v9-343} and~\ref{tab:v9-80} summarize the end-to-end results across false-alarm penalties $H \in \{3\mathrm{k}, 30\mathrm{k}, 50\mathrm{k}\}$ and gating compute weights $g \in \{0,0.25\}$ (using actual MiniCheck input tokens: 1,570,823 on 343 sources and 469,525 on 80 holdout sources).

\begin{table*}[!t]\centering
\caption{End-to-end verification loss on 343 primary sources (1,704 sentences, 132 errors). Qwen4-35B-A3B BF16, $B=100\mathrm{k}$, $\rho=8$.}
\label{tab:v9-343}
\footnotesize\setlength{\tabcolsep}{3pt}\renewcommand{\arraystretch}{1.04}
\begin{tabular*}{\linewidth}{@{\extracolsep{\fill}}llrrrrrrr@{}}
\toprule
Policy & Setting & TP/FP/FN & Calls & Compute $C$ & $H=3\mathrm{k}$ & $H=30\mathrm{k}$ & $H=50\mathrm{k}$ & $P(\mathrm{win})$ \\
\midrule
Full Batch & Uncached & 83/98/49 & 343 & 368.6k & 5.563 & 8.209 & 10.169 & -- \\
All-Flag & No verifier & 132/1572/0 & 0 & 0 & $\mathbf{4.716}$ & 47.160 & 78.600 & -- \\
All-Pass & No verifier & 0/0/132 & 0 & 0 & 13.200 & 13.200 & 13.200 & -- \\
\midrule
Full Single & Uncached & 85/85/47 & 1,704 & 1,909.1k & 6.864 & 9.159 & 10.859 & 0.1\% \\
Full Single & Gemini ($\gamma=0.10$) & 85/85/47 & 1,704 & 536.2k & 5.491 & 7.786 & 9.486 & 55.7\% \\
Full Single & Anthropic ($\alpha=1.25$, $\gamma=0.10$) & 85/85/47 & 1,704 & 620.7k & 5.576 & 7.871 & 9.571 & 46.8\% \\
Full Single & OpenAI ($\gamma=0.50$) & 85/85/47 & 1,704 & 1,146.4k & 6.101 & 8.396 & 10.096 & 7.6\% \\
Hybrid-1024 & Gemini & 88/89/44 & 1,006 & 475.4k & 5.142 & $\mathbf{7.545}$ & $\mathbf{9.325}$ & 96.2\% \\
Hybrid-1024 & Anthropic & 88/89/44 & 1,006 & 524.4k & 5.191 & 7.594 & 9.374 & 92.7\% \\
Hybrid-1024 & OpenAI & 88/89/44 & 1,006 & 871.8k & 5.539 & 7.942 & 9.722 & -- \\
\midrule
MiniCheck Standalone & $g=0$ & 75/171/57 & 0 & 0k & 6.213 & 10.830 & 14.250 & -- \\
 & $g=0.25$ & 75/171/57 & 0 & 392.7k & 6.606 & 11.223 & 14.643 & -- \\
Top-3 MB: Length & -- & 50/54/82 & 343 & 360.3k & 8.722 & 10.180 & 11.260 & -- \\
Top-3 MB: MiniCheck & $g=0$ & 58/55/74 & 343 & 360.5k & 7.925 & 9.410 & 10.510 & 0.0\% \\
 & $g=0.25$ & 58/55/74 & 343 & 753.2k & 8.318 & 9.803 & 10.903 & -- \\
Binary Cascade: MC$\to$Single & $g=0$ & 58/31/74 & 246 & 306.3k & 7.799 & 8.636 & $\mathbf{9.256}$ & -- \\
 & $g=0.25$ & 58/31/74 & 246 & 699.1k & 8.192 & 9.029 & 9.649 & -- \\
3-Way MB $[0.2,0.8)$ & $g=0$ & 74/119/58 & 138 & 157.2k & 6.314 & 9.527 & 11.907 & 10.5\% \\
 & $g=0.25$ & 74/119/58 & 138 & 549.9k & 6.707 & 9.920 & 12.300 & 3.2\% \\
\bottomrule
\end{tabular*}
\tableNote{Loss is in millions of uncached input-token equivalents. Bold marks the minimum for each $H$ and gate setting. At $H=50\mathrm{k}$, Binary Cascade leads at $g=0$ (9.256M) and Hybrid-1024 Gemini at $g=0.25$ (9.325M). $P(\mathrm{win})$ compares each policy with Full Batch at $H=3\mathrm{k}$ over 2,000 source-clustered bootstrap resamples. Single $P(\mathrm{win})$ entries use $g=0$. A dash denotes an unreported comparison. MB denotes mini-batch.}
\end{table*}

\begin{table*}[!t]\centering
\caption{Prospective holdout on 80 unseen RAGTruth sources (474 sentences, 34 errors, no retuning). Qwen4-35B-A3B BF16, $B=100\mathrm{k}$, $\rho=8$.}
\label{tab:v9-80}
\footnotesize\setlength{\tabcolsep}{3pt}\renewcommand{\arraystretch}{1.04}
\begin{tabular*}{\linewidth}{@{\extracolsep{\fill}}llrrrrrr@{}}
\toprule
Policy & Setting & TP/FP/FN & Calls & Compute $C$ & $H=3\mathrm{k}$ & $H=30\mathrm{k}$ & $H=50\mathrm{k}$ \\
\midrule
Full Batch & Uncached & 17/42/17 & 80 & 89.7k & 1.916 & 3.050 & 3.890 \\
All-Flag & No verifier & 34/440/0 & 0 & 0 & $\mathbf{1.320}$ & 13.200 & 22.000 \\
All-Pass & No verifier & 0/0/34 & 0 & 0 & 3.400 & 3.400 & 3.400 \\
\midrule
Full Single & Uncached & 18/40/16 & 474 & 562.8k & 2.283 & 3.363 & 4.163 \\
Full Single & Gemini & 18/40/16 & 474 & 140.6k & 1.861 & 2.941 & 3.741 \\
 & Anthropic & 18/40/16 & 474 & 161.5k & 1.881 & 2.961 & 3.761 \\
Hybrid-1024 & Gemini & 18/40/16 & 302 & 125.8k & 1.846 & 2.926 & 3.726 \\
 & Anthropic & 18/40/16 & 302 & 138.1k & 1.858 & 2.938 & 3.738 \\
\midrule
MiniCheck Standalone & $g=0$ & 21/60/13 & 0 & 0k & 1.480 & 3.100 & 4.300 \\
 & $g=0.25$ & 21/60/13 & 0 & 117.4k & 1.597 & 3.217 & 4.417 \\
Top-3 MB: Length & -- & 7/15/27 & 80 & 87.2k & 2.832 & 3.237 & 3.537 \\
Top-3 MB: MiniCheck & $g=0$ & 15/19/19 & 80 & 87.2k & 2.044 & $\mathbf{2.557}$ & 2.937 \\
 & $g=0.25$ & 15/19/19 & 80 & 204.5k & 2.162 & $\mathbf{2.675}$ & 3.055 \\
Binary Cascade: MC$\to$Single & $g=0$ & 12/11/22 & 81 & 98.1k & 2.331 & 2.628 & $\mathbf{2.848}$ \\
 & $g=0.25$ & 12/11/22 & 81 & 215.5k & 2.449 & 2.746 & $\mathbf{2.966}$ \\
3-Way MB $[0.2,0.8)$ & $g=0$ & 20/49/14 & 43 & 51.1k & 1.598 & 2.921 & 3.901 \\
 & $g=0.25$ & 20/49/14 & 43 & 168.4k & 1.715 & 3.038 & 4.018 \\
\bottomrule
\end{tabular*}
\tableNote{Loss is in millions of uncached input-token equivalents. For MiniCheck-dependent policies, $g=0$ gives the idealized lower bound with free gating. Deployment comparisons use $g=0.25$. Bold marks the minimum for each $H$ and gate setting.}
\end{table*}

\begin{figure*}[!t]\centering
\includegraphics[width=0.91\textwidth]{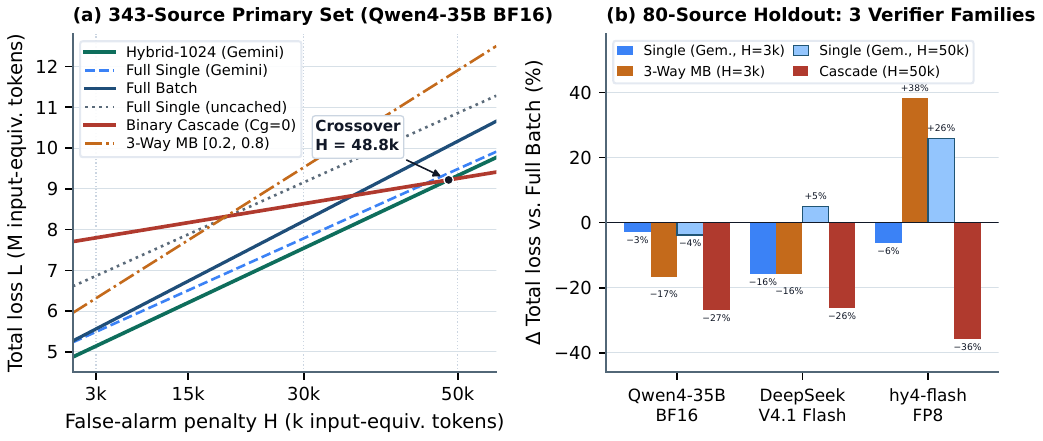}
\caption{End-to-end verification loss across cost regimes and verifier families ($g=0$). (a) On the 343-source primary set (\texttt{Qwen4-35B-A3B} BF16, $B=100\mathrm{k}$), among the plotted policies, Gemini-cached Hybrid-1024 leads across low and moderate false-alarm penalties before crossing Binary Cascade at $H=48.8\mathrm{k}$. (b) On the 80-source unseen holdout across three verifier families, Gemini-cached Full Single beats Full Batch at $H=3\mathrm{k}$ and Binary Cascade has the lowest estimated loss at $H=50\mathrm{k}$ on all three models, whereas false-alarm sensitivity under Single and low-$H$ three-way routing vary by verifier.}
\label{fig:v9-cost}
\end{figure*}

At $H=3\mathrm{k}$, no verification policy beats the zero-compute All-Flag baseline on Qwen4-35B-A3B ($4.716\mathrm{M}$ on 343 sources; $1.320\mathrm{M}$ on 80). Hy4-flash is the exception: its Gemini-cached Full Single reaches $1.033\mathrm{M}$ on the same 80-source holdout (Table~\ref{tab:p2plus}). All-Flag itself beats All-Pass because $H/(H+B)=2.9\%$ is below the observed error rate of $7.2$--$7.8\%$. Five further findings compare verification-based policies (Fig.~\ref{fig:v9-cost}):
\begin{enumerate}
\item \textbf{Single-sentence calls are cleaner than batching, but uncached compute wipes out the gain.} On 343 sources, Full Single catches slightly more errors than Full Batch ($85$ vs.\ $83$ TP) while cutting false alarms by 13 ($85$ vs.\ $98$ FP). It also holds on the 80-source holdout ($18/40$ vs.\ $17/42$). Yet without prefix caching, Full Single burns $5.2\times$ more compute ($1{,}909.1\mathrm{k}$ vs.\ $368.6\mathrm{k}$), increasing $H=3\mathrm{k}$ loss by $+1.30\mathrm{M}$ (bootstrap win rate $0.1\%$).
\item \textbf{Cached Single and Hybrid-1024 depend directly on the cache discount $\gamma$.} Define the shared prefix per source as $S_d = \min I_{\mathrm{single}} - 5$, and let Hybrid-1024 route only long multi-sentence sources ($S_d \ge 1{,}024$, $m \ge 2$; 138/343 primary and 33/80 holdout sources) to cached Single while keeping short sources on Batch. Under aggressive caching ($\gamma=0.10$, Gemini/Anthropic), Full Single pulls level with Batch at $H=3\mathrm{k}$ ($5.49\mathrm{M}/5.58\mathrm{M}$ vs.\ $5.56\mathrm{M}$) and pulls ahead at $H=30\mathrm{k}$ ($7.79\mathrm{M}/7.87\mathrm{M}$ vs.\ $8.21\mathrm{M}$). Among verification-based policies, Hybrid-1024 catches $88/89/44$ on 343 sources and achieves the lowest estimated losses at $H=3\mathrm{k}$ and $H=30\mathrm{k}$ ($5.14\mathrm{M}/5.19\mathrm{M}$ and $7.55\mathrm{M}/7.59\mathrm{M}$; bootstrap win rate $96.2\%/92.7\%$, though 95\% clustered CIs $[-953\mathrm{k}, +58\mathrm{k}]$ and $[-906\mathrm{k}, +104\mathrm{k}]$ still cross zero). Under OpenAI's weaker cache discount ($\gamma=0.50$), Full Single falls behind Batch ($6.10\mathrm{M}$) and Hybrid-1024's margin nearly disappears ($5.54\mathrm{M}$ vs.\ $5.56\mathrm{M}$).
\item \textbf{Top-3 saves little verifier compute and increases missed errors on the primary set.} MiniCheck Top-3 catches more errors than Length Top-3 ($58$ vs.\ $50$ TP on 343 sources, 95\% CI $[-2, +19]$; $15$ vs.\ $7$ on 80, 95\% CI $[+3, +15]$). Yet it misses more errors than Full Batch ($\mathrm{FN}=74$ vs.\ $49$ on 343) while reducing verifier cost by only 2.2\% before gating ($360.5\mathrm{k}$ vs.\ $368.6\mathrm{k}$ input-token equivalents; the shared reference dominates). With the $0.25\times$ gate, total cost is $753.2\mathrm{k}$, and at $H=3\mathrm{k}$ Top-3 loses to Full Batch on both cohorts ($8.318\mathrm{M}$ vs.\ $5.563\mathrm{M}$; $2.162\mathrm{M}$ vs.\ $1.916\mathrm{M}$).
\item \textbf{Routing depends on both $H$ and $C_g$.} Binary cascading sends every MiniCheck positive $\text{score} \ge 0.5$ to 35B Single and catches 58 TP on 343 sources and 12 on 80. Its 31 and 11 false alarms produce the lowest estimated $H=50\mathrm{k}$ loss on both cohorts ($9.256\mathrm{M}$ on 343 at $g=0$; $2.848\mathrm{M}/2.966\mathrm{M}$ on 80), but its low recall is costly at $H=3\mathrm{k}$. On 343 sources, the paired Cascade$-$Hybrid difference at $H=50\mathrm{k}$ is $-69\mathrm{k}$ at $g=0$ (95\% CI $[-1.34\mathrm{M},+1.30\mathrm{M}]$); adding the $0.25\times$ gate changes the point difference to $+324\mathrm{k}$ (95\% CI $[-0.92\mathrm{M},+1.69\mathrm{M}]$). Three-way routing auto-flags scores $\ge 0.8$, auto-passes scores $<0.2$, and mini-batches only uncertain sentences in $[0.2,0.8)$. It cuts 35B calls to 138 on 343 sources and 43 on 80, recovers 16 TP over binary cascading on 343 sources ($74$ vs.\ $58$), and outperforms Full Batch and Full Single at $H=3\mathrm{k}$ on the 80-source holdout ($1.598\mathrm{M}/1.715\mathrm{M}$ vs.\ $1.916\mathrm{M}$), but remains sensitive to MiniCheck false alarms as $H$ rises.
\item \textbf{Cross-family holdout separates structural invariants from model-dependent boundaries.} We repeat the 80-source holdout protocol on \texttt{DeepSeek V4.1 Flash 1214} (SiliconFlow FP8) and \texttt{tencent/hy4-flash} (Tencent FP8; 1,412/1,412 calls valid, zero reasoning tokens; Table~\ref{tab:p2plus}). Three patterns recur across the three verifiers: (i)~Full Single catches more errors than Full Batch ($+1, +4, +2$ TP); (ii)~uncached Single loses to Batch at $H=3\mathrm{k}$, whereas Gemini-cached Single ($\gamma=0.10$) beats Batch on all three families ($-2.9\%, -15.9\%, -6.4\%$ loss); (iii)~MiniCheck Top-3 yielded more true positives than Length Top-3 on all three verifiers ($+8, +4, +10$ TP). Binary Cascade also has the lowest estimated high-FP loss at $H=50\mathrm{k}$ on every model ($2.85\mathrm{M}, 2.95\mathrm{M}, 2.85\mathrm{M}$ at $g=0$). Two boundaries vary by model: unlike \texttt{Qwen4-35B} (where Single reduces FP from 42 to 40), Single raises FP on \texttt{DeepSeek} ($42 \to 53$) and \texttt{hy4-flash} ($71 \to 97$); and because \texttt{hy4-flash} already achieves high batch recall ($26/34$ TP vs.\ $17/34$ and $16/34$), cached Single leads at $H=3\mathrm{k}$ ($1.033\mathrm{M}$) while 3-Way Mini-Batch trails Batch ($1.525\mathrm{M}$ vs.\ $1.103\mathrm{M}$), reversing the low-$H$ ordering seen on \texttt{Qwen4-35B} and \texttt{DeepSeek}.
\end{enumerate}

\begin{figure*}[!t]\centering
\includegraphics[width=0.95\textwidth]{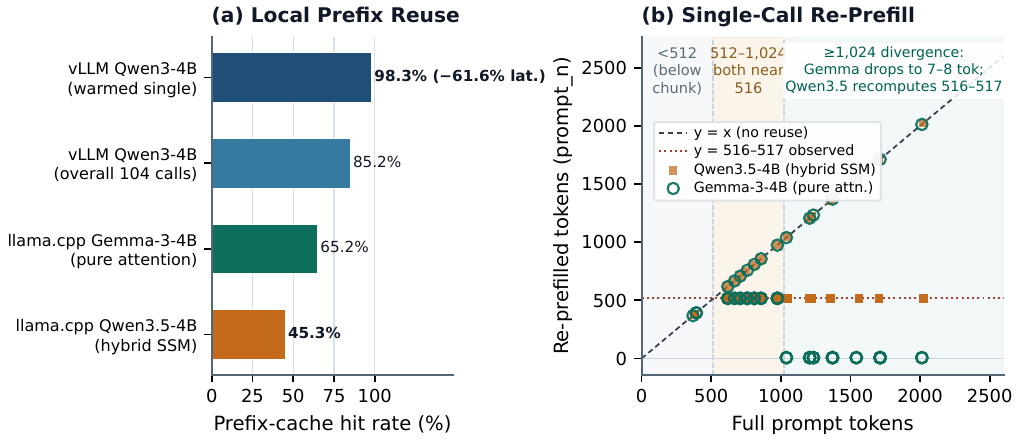}
\caption{Measured local prefix caching across engines and model architectures on 16 sources. (a) Overall and single-wave prefix-cache hit rates across \texttt{vLLM} (\texttt{Qwen3-4B}) and \texttt{llama.cpp} (\texttt{Gemma-3-4B} pure attention vs.\ \texttt{Qwen3.5-4B} hybrid SSM). (b) Actual re-prefilled tokens (\texttt{prompt\_n}) on the \texttt{llama.cpp} single-call wave: beyond 1,024 tokens, pure-attention \texttt{Gemma-3-4B} drops to 7--8 recomputed tokens while hybrid \texttt{Qwen3.5-4B} recomputed 516--517 tokens on 71/72 follow-ups.}
\label{fig:v9-cache}
\end{figure*}

\subsection{Real Prefix Caching Across Model Architectures}
\label{sec:results-cache}

Pricing tables treat prefix caching as a uniform discount $\gamma$. We measure realized reuse directly by running single-sentence verification against local inference engines and contrasting model architectures.

Table~\ref{tab:cache} and Fig.~\ref{fig:v9-cache} report direct measurements on 16 local sources across two serving engines; \texttt{prompt\_n} denotes the number of newly evaluated prompt tokens: \texttt{llama-server} (\texttt{llama.cpp} build 10672, 88 single-sentence calls: 16 cold first calls plus 72 follow-ups) and \texttt{vLLM} (\texttt{0.35.0+rocm101}, 104 matched calls per off/on arm: 16 batch plus 88 single). Enabling prefix caching causes zero sentence-verdict flips on every tested model, yet realized prefix reuse splits sharply by model state architecture:

\begin{table}[!t]\centering\small
\caption{Measured local prefix caching on 16 sources (zero sentence-verdict flips on all models; vLLM single wave ran after batch warm-up, see text).}
\label{tab:cache}
\tableStyle\setlength{\tabcolsep}{1.8pt}
\begin{tabular*}{\linewidth}{@{\extracolsep{\fill}}lrrr@{}}
\toprule
Model (Engine / Arch.) & Reuse & Lat.\ $\Delta$ & Key Metric \\
\midrule
Gemma-3-4B (llama / Attn.) & 65.2\% & $-31.2\%$ & 7--8 tok ($\ge 1\mathrm{k}$) \\
Qwen3.5-4B (llama / SSM) & 45.3\% & $-27.8\%$ & 516--517 tok ($\ge 1\mathrm{k}$) \\
Qwen3-4B (vLLM / Attn.) & 85.2\%$^\dagger$ & $-49.6\%$ & 0/176 flips \\
\bottomrule
\end{tabular*}
\tableNote{$^\dagger$Overall 104 calls (97,056/113,919 tok); single wave: 98.3\% warmed (first 16 calls 98.2\%; 72 repeat calls 98.3\%; combined 95,792/97,497), wall time $12.94\mathrm{s}\to 4.97\mathrm{s}$ ($-61.6\%$); total 104-call wall time $-49.6\%$ ($15.27\mathrm{s}\to 7.70\mathrm{s}$).}
\end{table}

\begin{itemize}\setlength{\itemsep}{6pt}
\item \textbf{Pure-attention \texttt{Gemma-3-4B} (\texttt{llama.cpp})} reuses 65.2\% of all prompt tokens ($63{,}652/97{,}636$, cutting inference time by $31.2\%$ from $23.35\mathrm{s}$ to $16.06\mathrm{s}$). Recomputation follows three bands: no block reuse below 512 tokens (1 follow-up); 517 recomputed tokens between 512 and 1,024 tokens (33 follow-ups); and a sharp drop to \textbf{7--8 recomputed tokens} (over 99\% reuse) on all 38/38 follow-ups beyond 1,024 tokens.
\item \textbf{Hybrid Gated DeltaNet \texttt{Qwen3.5-4B} (\texttt{llama.cpp})} achieves only 45.3\% total reuse ($44{,}119/97{,}404$; latency $-27.8\%$ from $22.92\mathrm{s}$ to $16.55\mathrm{s}$). Across all 72 follow-up calls, \textbf{71/72 remain locked at 516--517 recomputed tokens} (70 at 516, 1 at 517; the sole exception has total length 385 below one 512-token block). On all 38/38 long follow-ups beyond 1,024 tokens---despite 99.80\% shared tokenizer prefix overlap---the recomputation count matches a 512-token checkpoint interval~\cite{marconi2025}.
\item \textbf{\texttt{vLLM} cross-engine replication.} We replicated the 16-source off/on cache audit in \texttt{vLLM} (\texttt{0.35.0+rocm101}) using official pure-attention \texttt{Qwen/Qwen3-4B} ($T=0$, seed 46819, reasoning disabled). Across 104 matched calls per arm (176 sentence verdicts: 88 batch $+$ 88 single), the cache-on run showed \textbf{0/176 sentence-verdict flips}, \textbf{85.2\%} overall prefix reuse ($97{,}056/113{,}919$ tokens via \texttt{/metrics}), a $49.6\%$ reduction in total wall time ($15.27\mathrm{s} \to 7.70\mathrm{s}$), and a \textbf{61.6\%} reduction in single-wave wall time ($12.94\mathrm{s} \to 4.97\mathrm{s}$). In the cache-off arm, the single wave ran first; in the cache-on arm, a batch wave ($7.7\%$ system-prompt reuse, $1{,}264/16{,}422$) ran immediately before the single wave on the same instance. The 16 first cache-on single calls hit batch-warmed source prefixes ($15{,}984/16{,}277 = 98.2\%$), matching the 72 repeat calls ($79{,}808/81{,}220 = 98.3\%$; combined $95{,}792/97{,}497 = 98.3\%$).
\end{itemize}

For a hybrid SSM verifier, the 516 recomputed tokens per follow-up sentence leave the discounted $\gamma\Delta I_{\mathrm{read}}$ term and enter $\Delta I_{\mathrm{unc}}$ in Eq.~\eqref{eq:plugin}. This reduces the cache savings available to single-sentence and hybrid policies.

\section{Minimum Audit Checklist and Scope}
\label{sec:checklist}

All four layers point to one engineering rule: \emph{an upstream ranking score is not a sufficient statistic for downstream verification loss.} Before deploying or reporting a budgeted verification pipeline, practitioners should run five low-cost checks:
\begin{enumerate}
\item \textbf{Test construct mismatch on identical scores.} Report each frozen selector on at least two distinct target definitions (e.g., factual content vs.\ evidence support or check-worthiness) with source-clustered simultaneous CIs.
\item \textbf{Report per-report budgets against character length and state $J$.} For online workflows, benchmark per-report $k$ against character length, disclose the annotated denominator $J$ on sparse datasets, and state whether selectors are zero-shot or in-domain fine-tuned.
\item \textbf{Decompose any offline global top-$K$ gain with Exact ARC.} Whenever global top-$K$ results are reported, separate cross-report allocation from within-report ranking, coverage capture from conditional precision, and report the interaction $I$ and annotation coverage rate.
\item \textbf{Measure real Batch/Single verdicts and engine-level prefix reuse.} Do not treat provider pricing tables as realized cache rates; measure actual recomputed prompt tokens and verdict flip rates on the target model architecture and serving engine.
\item \textbf{Evaluate Eq.~\eqref{eq:plugin} across $(H, B, C_g, \gamma)$ regimes with clustered bootstraps.} Check whether the optimal policy changes across realistic false-alarm penalties, gating compute costs, and cache discounts, and verify generalization on an untouched holdout set.
\end{enumerate}

\textbf{Scope and limitations.} We evaluate selection on coding-agent reports and end-to-end verification on English news and meeting summaries. The experiments do not measure how alarms affect later agent actions; the three verifiers share one holdout set; cache pricing is modeled, and local reuse measurements apply to the tested model--engine combinations. All learned evidence-free selectors were evaluated without in-domain fine-tuning.

\section{Conclusion}
\label{sec:conclusion}

Selecting sentences accurately on an offline benchmark does not ensure cheaper or safer verification. Holding candidate text, model weights, and reference evidence fixed, we find that target labels can reverse selector rankings, sparse annotation inflates apparent gains through coverage, and better selection does not necessarily lower verification loss once execution interface, penalties, and cache behavior are included. Exact ARC Decomposition separates coverage from conditional precision; a cache-aware cost model and a five-item audit checklist make these trade-offs measurable in deployment.

\section*{Data and Code Availability}
Code, numerical verification results, selected serving measurements, and Lean proofs are available at \url{https://github.com/But-Not-Yet/claim-verify-audit}. The repository supports offline reanalysis of the released results; it excludes original prompts, model response text, and third-party corpora.

\section*{Formal Verification and Use of LLMs}
\textbf{Formal verification.} We used Lean 4 and Mathlib to verify the algebraic identities underlying Eqs.~\eqref{eq:loss}--\eqref{eq:kitagawa} and the worst-case bounds in Section~\ref{sec:results-quota}. The formalization treats empirical counts, including the overlap of unlabeled selections, as inputs.

\textbf{Use of LLMs.} The author used ChatGPT 6.3 Astra and DeepSeek V4.1 Flash 1214 for literature review, code development, and language editing. The author carefully reviewed and evaluated the LLM-generated suggestions, text, and code, and assumes full responsibility for the integrity and accuracy of the manuscript.

\FloatBarrier
\appendices

\begin{table*}[!t]\centering\small
\caption{FaithDetector: training and zero-shot transfer for 15 evidence-free selectors (Claimify~\cite{metropolitansky2025} + CACDD~\cite{cacdd}; 340/73/109/91 split).}
\label{tab:provenance}
\footnotesize\setlength{\tabcolsep}{3pt}\renewcommand{\arraystretch}{1.02}
\begin{tabular*}{\linewidth}{@{\extracolsep{\fill}}L{0.20\textwidth}L{0.07\textwidth}L{0.22\textwidth}L{0.18\textwidth}L{0.12\textwidth}L{0.14\textwidth}@{}}
\toprule
Model / Family & View & Encoder \& Readout & Training Labels & Target Eval & Checkpoints / Seeds \\
\midrule
mmBERT Full (main), Sent. & Full / Sent. & Token encoder + sentence mean linear head & Claimify + CACDD claims & Zero-shot & Main checkpoint \\
\addlinespace[1.5pt]
archive-mmBERT & Full & Token encoder (mmBERT) & Claimify + CACDD claims & Zero-shot & Archived checkpoint \\
\addlinespace[1.5pt]
archive-BiLSTM, BiSSM & Full & Frozen mmBERT vectors + BiLSTM / diag.\ BiSSM & Claimify + CACDD claims & Zero-shot & Archived checkpoints \\
\addlinespace[1.5pt]
Harrier logistic, RBF ridge & Sent. & Frozen Harrier-0.6B~\cite{harrier2026} + linear / RBF head & Claimify + CACDD claims & Zero-shot & Deterministic fit \\
\addlinespace[1.5pt]
Harrier Transformer (6) & Full / Sent. & Frozen Harrier + 1-layer 4-head Transformer & Claimify + CACDD claims & Zero-shot & Seeds 11/23/37 $\times$ F/S \\
\addlinespace[1.5pt]
Char.\ NB, TF-IDF LR & Sent. & Surface character $n$-gram statistics & Claimify + CACDD claims & Zero-shot & Deterministic fit \\
\bottomrule
\end{tabular*}
\end{table*}

\begin{figure*}[!t]\centering
\includegraphics[width=0.96\textwidth]{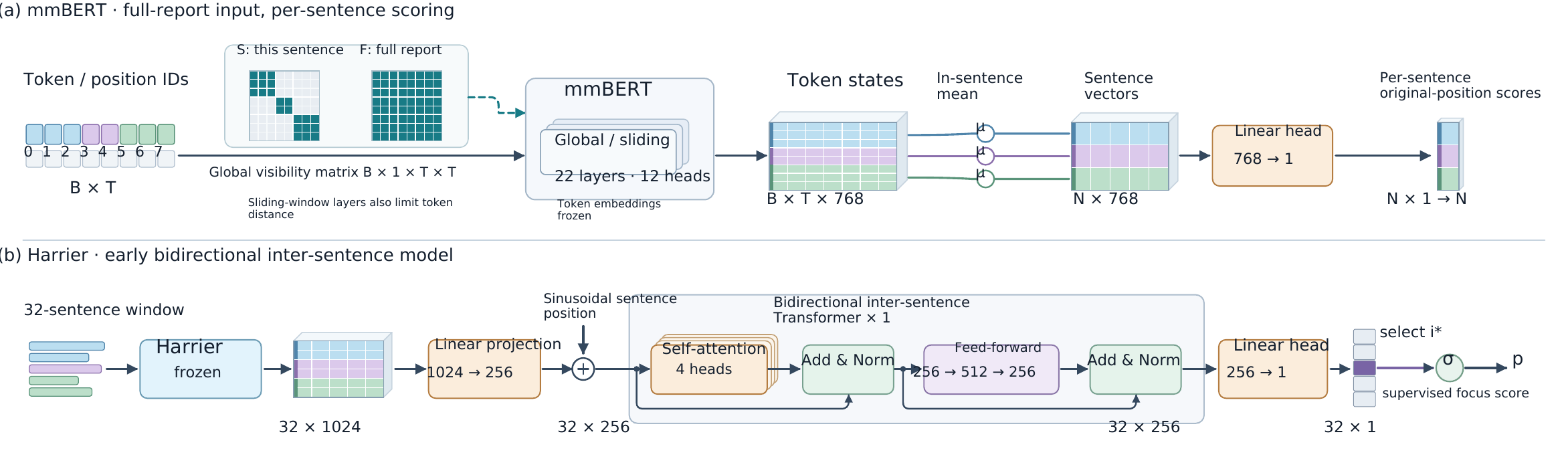}
\caption{Tensor flows of the two evidence-free sentence-selection families: (a) full-report vs.\ block-diagonal sentence-only \texttt{mmBERT}; (b) frozen \texttt{Harrier} sentence vectors passed through a linear projection and a 1-layer bidirectional Transformer. Neither inspects external reference evidence.}
\label{fig:tensor}
\end{figure*}

\section{Dataset Filtering and Alignment Details}
\label{app:data}

Because our audit isolates one variable per layer, each benchmark uses a clean aligned subset rather than raw corpus totals:
\begin{itemize}
\item \textbf{ANAH, ExpertQA, and Knesset:} Chinese ANAH contains 5,221 aligned sentences (133 negatives; raw corpus 5,582); English ANAH contains 6,598 sentences (98 negatives; raw corpus 6,606); ExpertQA contains 10,428 aligned sentences including 9,546 dual-labeled sentences (from 2,177 questions); Knesset contains 14,437 original sentence positions across 1,217 speeches, of which 4,283 carry author ground-truth annotations (10,154 unannotated neighbors).
\item \textbf{FaithDetector (426 reports):} Starting from official Figshare v2 (435 reports), we remove 9 reports with cross-role text overlap (e.g., \texttt{n047}), leaving 426 reports (8,092 candidate sentences; 4,745 prose sentences). Author claim-level verdicts from \texttt{annotations.jsonl} map via exact match to 1,229 annotated prose sentences (15.2\% overall coverage; 25.9\% prose coverage; 0\% non-prose coverage) with 293 known errors.
\item \textbf{RAGTruth and TofuEval (343 primary + 80 holdout):} From RAGTruth news, removing 7 historical overlaps from the 150-article test split yields \texttt{eval} (143 sources, 765 sentences, 43 errors; one response per article); removing 75 overlaps from the 793-article train split and sampling yields \texttt{replication} (150 sources, 812 sentences, 64 errors). From TofuEval MeetingBank, sampling one summary per meeting across all 50 meetings yields \texttt{meeting} (50 sources, 127 sentences, 25 errors). Together these form the 343 primary sources (1,704 sentences, 132 errors). The prospective \texttt{reserve} holdout comprises 80 disjoint RAGTruth sources (474 sentences, 34 errors; zero article overlap with the 343 primary sources).
\end{itemize}

\section{Selector Provenance and Architecture Layouts}
\label{app:provenance}

All 15 evidence-free learned selectors evaluated on FaithDetector are trained on Claimify~\cite{metropolitansky2025} $+$ CACDD~\cite{cacdd} (340 training responses / 2,808 sentences; train/early-stop/calibration/dev splits of 340/73/109/91 responses across 334/73/87/80 independent source groups). Near-duplicate filtering confirmed zero shared responses, sources, or normalized sentences with ANAH. Table~\ref{tab:provenance} documents all 15 selectors, and Fig.~\ref{fig:tensor} illustrates the two evidence-free tensor flows compared against evidence-aware MiniCheck.

\section{Auxiliary Length Upper Bounds}
\label{app:bounds}

To bound how much signal raw character length alone can carry under a tight false-routing cap $k_{\mathrm{neg}}$ (here $k_{\mathrm{neg}} = 3$ negative sentences), we compare three quantities: $U(k_{\mathrm{neg}})$, the post-hoc upper bound over all deterministic length-bin rules that admit at most $k_{\mathrm{neg}}$ negatives (an empirical capacity bound, not an implementable online threshold); $M_F(k_{\mathrm{neg}})$, the post-hoc threshold upper bound of full-report \texttt{mmBERT}; and realizable monotone length rules favoring longer ($\uparrow$) or shorter ($\downarrow$) sentences. On Chinese ANAH (133 negatives), $U(3)=1{,}411$, monotone $\uparrow = 484$, and $M_F(3)=2{,}566$; on English ANAH (98 negatives), $U(3)=4{,}230$, monotone $\downarrow = 513$, and $M_F(3)=939$; on ExpertQA (1,989 negatives), $U(3)=377$, monotone $\uparrow = 7$, and $M_F(3)=15$. The reversal between $\uparrow$ and $\downarrow$ confirms that character-length direction itself is benchmark- and construct-dependent.

\section{FaithDetector Coverage Views and 15-Model Breakdown}
\label{app:faith}

Tables~\ref{tab:arc426}, \ref{tab:appcoverage}, and~\ref{tab:allmodels} provide the $2 \times 2$ Exact ARC grid, the three-view coverage comparison (global pool, common annotated pool, per-report $k=1$), and the complete per-report $k=3$ breakdown for all 15 learned selectors on 426 FaithDetector reports.

For the global prose comparison, the worst-case calculation is $[-260+u,186-u]$, where $u$ is the number of unannotated selections shared by the two methods. The recorded bounds imply an overlap of $u=51$, giving $[-209,+135]$ TP.

\begin{table}[!htb]\centering\small
\caption{FaithDetector prose $K=426$: Exact ARC $2\times 2$ cells (TP and annotated count $J$).}
\label{tab:arc426}
\tableStyle\setlength{\tabcolsep}{4pt}
\begin{tabular*}{\linewidth}{@{\extracolsep{\fill}}llrr@{}}
\toprule
Allocation & Ranking & TP & $J$ \\
\midrule
Length & Length & 53 & 150 \\
Length & mmBERT & 47 & 158 \\
mmBERT & Length & 78 & 248 \\
mmBERT & mmBERT & 69 & 256 \\
\bottomrule
\end{tabular*}
\end{table}

\begin{table}[!htb]\centering\small
\caption{FaithDetector (426 reports): three budget views (TP / annotated $J$). Table~\ref{tab:perreport} reports analytic tie expectation; the per-report $k=1$ row here uses deterministic tie-breaking, accounting for a one-TP difference for each method.}
\label{tab:appcoverage}
\tableStyle\setlength{\tabcolsep}{2.5pt}
\begin{tabular*}{\linewidth}{@{\extracolsep{\fill}}lrr@{}}
\toprule
Budget View & Length (TP/$J$) & mmBERT (TP/$J$) \\
\midrule
Global $K=426$ (all 8,092) & 45/133 (33.8\%) & 68/248 (27.4\%) \\
Common 1,229 pool, $K=426$ & 130/426 & 107/426 \\
Per-report $k=1$ (all 8,092) & 62/229 & 54/274 \\
\bottomrule
\end{tabular*}
\end{table}

\begin{table}[!htb]\centering\small
\caption{FaithDetector per-report $k=3$: exact TP, $\Delta$TP vs.\ character length (133 TP), and 95\% clustered CIs for all 15 learned selectors.}
\label{tab:allmodels}
\footnotesize\renewcommand{\arraystretch}{1.06}\setlength{\tabcolsep}{2pt}
\begin{tabular*}{\linewidth}{@{\extracolsep{\fill}}L{0.53\columnwidth}rrr@{}}
\toprule
Selector & TP & $\Delta$TP & 95\% CI \\
\midrule
mmBERT Full (main) & 116 & $-17$ & $[-30,-4]$ \\
mmBERT Sent. & 114 & $-19$ & $[-33,-5]$ \\
mmBERT Full (archive) & 116 & $-17$ & $[-30,-4]$ \\
BiLSTM readout (archive) & 117 & $-16$ & $[-29,-3]$ \\
BiSSM readout (archive) & 116 & $-17$ & $[-30,-4]$ \\
Char.\ TF-IDF LR & 86 & $-47$ & $[-64,-31]$ \\
Char.\ $n$-gram NB & 116 & $-17$ & $[-28,-5]$ \\
Harrier logistic & 106 & $-27$ & $[-39,-15]$ \\
Harrier RBF ridge & 113 & $-20$ & $[-31,-9]$ \\
Sent.\ Transformer Full (s11) & 109 & $-24$ & $[-38,-10]$ \\
Sent.\ Transformer Sent.\ (s11) & 112 & $-21$ & $[-34,-8]$ \\
Sent.\ Transformer Full (s23) & 104 & $-29$ & $[-43,-15]$ \\
Sent.\ Transformer Sent.\ (s23) & 109 & $-24$ & $[-37,-11]$ \\
Sent.\ Transformer Full (s37) & 105 & $-28$ & $[-41,-15]$ \\
Sent.\ Transformer Sent.\ (s37) & 108 & $-25$ & $[-39,-12]$ \\
\bottomrule
\end{tabular*}
\end{table}

\FloatBarrier

\section{343-Source Positive Control ARC Cells and CIs}
\label{app:positive}

Tables~\ref{tab:apparc} and~\ref{tab:positiveci} give the exact $K=343$ ARC grid ($\Delta\mathrm{Cov} \equiv 0$, $J=343$ in every cell) and per-source $k=1/2/3$ 95\% clustered CIs for the 343-source full-coverage control.

\begin{table}[!htb]\centering\small
\caption{343-source $K=343$ Exact ARC cells (TP; $J=343$ in all cells).}
\label{tab:apparc}
\tableStyle\setlength{\tabcolsep}{4pt}
\begin{tabular*}{\linewidth}{@{\extracolsep{\fill}}lrrrr@{}}
\toprule
Selector & $(L,L)$ & $(M,L)$ & $(L,M)$ & $(M,M)$ \\
\midrule
mmBERT & 33.78 & 30.00 & 33.00 & 32.00 \\
Novelty & 33.78 & 45.00 & 34.50 & 62.00 \\
MiniCheck & 33.78 & 52.50 & 49.00 & 83.00 \\
\bottomrule
\end{tabular*}
\end{table}

\begin{table}[!htb]\centering\small
\caption{343-source per-source $\Delta$TP over character length with 95\% clustered CIs.}
\label{tab:positiveci}
\tableStyle\setlength{\tabcolsep}{4pt}
\begin{tabular*}{\linewidth}{@{\extracolsep{\fill}}lrrr@{}}
\toprule
Selector & $k$ & $\Delta$TP vs.\ Length & 95\% CI \\
\midrule
mmBERT & 1 & $+4.5$ & $[-5.5, 15.5]$ \\
mmBERT & 2 & $+5.0$ & $[-7.5, 19.0]$ \\
mmBERT & 3 & $-2.0$ & $[-13.0, 9.0]$ \\
Novelty & 1 & $+5.5$ & $[-8.0, 19.0]$ \\
Novelty & 2 & $+9.5$ & $[-6.5, 25.0]$ \\
Novelty & 3 & $+8.5$ & $[-5.0, 23.0]$ \\
MiniCheck & 1 & $+30.5$ & $[+16.5, +45.0]$ \\
MiniCheck & 2 & $+26.0$ & $[+10.5, +42.0]$ \\
MiniCheck & 3 & $+19.0$ & $[+6.0, +32.0]$ \\
\bottomrule
\end{tabular*}
\end{table}

\begin{table*}[!t]\centering
\caption{Cross-family holdout on 80 unseen RAGTruth sources (474 sentences, 34 errors). $B=100\mathrm{k}$, $\rho=8$.}
\label{tab:p2plus}
\footnotesize\setlength{\tabcolsep}{3pt}\renewcommand{\arraystretch}{1.06}
\begin{tabular*}{\linewidth}{@{\extracolsep{\fill}}llrrrrrr@{}}
\toprule
Policy & Setting & TP/FP/FN & Calls & Compute $C$ & $H=3\mathrm{k}$ & $H=30\mathrm{k}$ & $H=50\mathrm{k}$ \\
\midrule
\multicolumn{8}{@{}l}{\textbf{DeepSeek V4.1 Flash (SiliconFlow FP8)}} \\[1pt]
Full Batch & Uncached & 16/42/18 & 80 & 86.5k & 2.013 & 3.147 & 3.987 \\
Full Single & Uncached & 20/53/14 & 474 & 546.8k & 2.106 & 3.537 & 4.597 \\
Full Single & Gemini & 20/53/14 & 474 & 133.6k & $\mathbf{1.693}$ & 3.124 & 4.184 \\
 & Anthropic & 20/53/14 & 474 & 154.0k & 1.713 & 3.144 & 4.204 \\
Top-3 MB: Length & -- & 11/26/23 & 80 & 84.2k & 2.462 & 3.164 & 3.684 \\
Top-3 MB: MiniCheck & $g=0$ & 15/35/19 & 80 & 84.2k & 2.089 & 3.034 & 3.734 \\
 & $g=0.25$ & 15/35/19 & 80 & 201.5k & 2.207 & 3.152 & 3.852 \\
Binary Cascade: MC$\to$Single & $g=0$ & 13/15/21 & 81 & 95.2k & 2.240 & $\mathbf{2.645}$ & $\mathbf{2.945}$ \\
 & $g=0.25$ & 13/15/21 & 81 & 212.6k & 2.358 & $\mathbf{2.763}$ & $\mathbf{3.063}$ \\
3-Way MB $[0.2,0.8)$ & $g=0$ & 19/49/15 & 43 & 49.6k & 1.697 & 3.020 & 4.000 \\
 & $g=0.25$ & 19/49/15 & 43 & 167.0k & 1.814 & 3.137 & 4.117 \\
\midrule
\multicolumn{8}{@{}l}{\textbf{hy4-flash (Tencent FP8)}} \\[1pt]
Full Batch & Uncached & 26/71/8 & 80 & 90.0k & 1.103 & 3.020 & 4.440 \\
Full Single & Uncached & 28/97/6 & 474 & 568.0k & 1.459 & 4.078 & 6.018 \\
Full Single & Gemini & 28/97/6 & 474 & 141.7k & $\mathbf{1.033}$ & 3.652 & 5.592 \\
 & Anthropic & 28/97/6 & 474 & 162.8k & 1.054 & 3.673 & 5.613 \\
Top-3 MB: Length & -- & 13/28/21 & 80 & 87.6k & 2.272 & 3.028 & 3.588 \\
Top-3 MB: MiniCheck & $g=0$ & 23/43/11 & 80 & 87.6k & 1.317 & 2.478 & 3.338 \\
 & $g=0.25$ & 23/43/11 & 80 & 205.0k & 1.434 & 2.595 & 3.455 \\
Binary Cascade: MC$\to$Single & $g=0$ & 18/23/16 & 81 & 98.9k & 1.768 & $\mathbf{2.389}$ & $\mathbf{2.849}$ \\
 & $g=0.25$ & 18/23/16 & 81 & 216.3k & 1.885 & $\mathbf{2.506}$ & $\mathbf{2.966}$ \\
3-Way MB $[0.2,0.8)$ & $g=0$ & 21/58/13 & 43 & 51.5k & 1.525 & 3.091 & 4.251 \\
 & $g=0.25$ & 21/58/13 & 43 & 168.8k & 1.643 & 3.209 & 4.369 \\
\bottomrule
\end{tabular*}
\tableNote{Loss is in millions of uncached input-token equivalents. Bold identifies the lowest loss among the displayed verification policies for each model and penalty setting. The verifier-independent baselines appear in Table~\ref{tab:v9-80} (All-Flag 1.320M at $H=3\mathrm{k}$ and All-Pass 3.400M).}
\end{table*}

\section{Execution Details, 4B Pilot, and Exploratory Boundaries}
\label{app:v9details}

\textbf{V9 BF16 execution and parsing reliability.} \mbox{OpenRouter} calls were pinned to the \texttt{coreweave} BF16 endpoint with \texttt{allow\_fallbacks=false}, \texttt{temperature=0}, and \texttt{seed=46819}; reasoning was disabled and verified at zero reasoning tokens on every request. Across the 343 primary sources (2,034 calls: 343 batch + 1,691 single, with 13 single-sentence sources sharing batch/single), 27 initial calls had formatting mismatches (5 resolved by permissive numbered parsing, 22 resolved by deterministic format-strict system retry), yielding 2,034/2,034 valid verdicts at \$0.135 total API cost. For Top-3 Mini-Batch on 343 sources ($m>3$: 254 sources; 31 identical MiniCheck/Length sets deduplicated; $m\le 3$: 89 sources reusing Full Batch), all 477 new calls completed cleanly (\$0.031; 29 format retries); for 3-way Mini-Batch ($[0.2, 0.8)$ uncertain sets with $\ge 2$ sentences), all 42 calls completed cleanly (\$0.003; 3 retries). On the 80-source holdout, all 554 Full Batch/Single calls (\$0.039; 6 format repairs) and 152 Top-3/3-way Mini-Batch calls (\$0.010; 10 identical Top-3 sets deduplicated) succeeded with 100\% valid verdicts.

\textbf{Cross-family holdout replication (80 unseen sources).} To test external validity beyond \texttt{Qwen4-35B-A3B} BF16, we executed the identical 80-source holdout schedule (474 sentences, 34 errors; 706 calls/model, 1,412/1,412 valid after 2 deterministic retries on \texttt{hy4-flash}; total API cost \$0.095; zero reasoning tokens; $T=0$, seed 46819) on \texttt{deepseek/deepseek-v4.1-flash-1214} (locked to SiliconFlow FP8) and \texttt{tencent/hy4-flash} (locked to Tencent FP8). Top-3 Length reuses the 10 identical-set sources deduplicated against MiniCheck Top-3, and 3-Way Mini-Batch uses the exact same 43-call per-source minibatch routing as Table~\ref{tab:v9-80}. Table~\ref{tab:p2plus} reports the full breakdown.

\textbf{96-source 4B pilot.} As a smaller-verifier reference (Table~\ref{tab:4b}), on 96 sources \texttt{Qwen3.5-4B} favors Full Batch ($2.54\mathrm{M}$ vs.\ $3.13\mathrm{M}$ loss), whereas \texttt{Gemma-3-4B} favors Full Single ($2.91\mathrm{M}$ vs.\ $3.38\mathrm{M}$), showing that interface preference differs between the two 4B verifiers. Historical 241-sentence shortlists cut input tokens by 45.6\% yet increased total loss by $+677\mathrm{k}$ (Gemma) and $+325\mathrm{k}$ (Qwen) due to missed errors.

\begin{table}[!ht]\centering\small
\caption{96-source 4B pilot: Full Batch vs.\ Full Single (TP/FP and default $H=3\mathrm{k}$ total loss in millions of uncached input-token equivalents).}
\label{tab:4b}
\tableStyle\setlength{\tabcolsep}{3pt}
\begin{tabular*}{\linewidth}{@{\extracolsep{\fill}}lrrr@{}}
\toprule
Verifier & Batch TP/FP & Single TP/FP & Batch / Single Loss \\
\midrule
Qwen3.5-4B & 11/10 & 10/42 & 2.54M / 3.13M \\
Gemma-3-4B & 3/23 & 13/69 & 3.38M / 2.91M \\
\bottomrule
\end{tabular*}
\end{table}

\textbf{Exploratory report-context boundary (official BF16).} Across 603 unique prompt pairs comparing \texttt{full\_report} versus \texttt{no\_report} context on official \texttt{Qwen4-35B-A3B} BF16 (1,206/1,206 calls ok, \$0.206), verdicts remained identical on 445 pairs ($252$ Supported$\to$Supported, $193$ Error$\to$Error) and flipped on 158 pairs ($144$ Supported$\to$Error, $14$ Error$\to$Supported). Because stripping surrounding report context couples coreference loss with true contextual dependence, this contrast is not a causal test of context dependence.

\textbf{35 unique alarms (LLM panel boundary).} On 35 unique alarms audited by a 3-model LLM panel (DeepSeek V4.1 Flash, Qwen4-35B, Kimi K3.1 Pro), blind ratings yielded 12 wrong / 11 N/A / 10 unclear / 1 correct / 1 tie (Fleiss $\kappa = 0.672$), with 28/35 containing truncated evidence. Because these are LLM-panel ratings rather than human gold labels, they are excluded from main policy comparisons.

\FloatBarrier
\clearpage
\IEEEtriggeratref{24}

\end{document}